\documentclass{article}

\usepackage[dblblindworkshop, final]{neurips_2026}

\usepackage{amsmath}
\usepackage{amssymb}
\usepackage{booktabs}
\usepackage{xcolor}
\usepackage{graphicx}
\usepackage{multirow}
\usepackage{enumitem}
\usepackage[utf8]{inputenc}
\usepackage[T1]{fontenc}
\PassOptionsToPackage{hyphens}{url}
\usepackage{hyperref}
\usepackage[capitalize,noabbrev]{cleveref}
\usepackage{microtype}
\usepackage{tabularx}
\usepackage{array}

\title{From Chatbot to Agent Fleet: A Deployment Pattern Taxonomy for Enterprise LLM Systems}

\workshoptitle{Managing Agents that Manage Agents: Workshop on Responsible Use of Meta-Agents}

\author{%
  Rudrendu Kumar Paul \\
  Boston University \\
  Boston, MA, USA \\
  \texttt{rudrendupaul2022@gmail.com} \\
  \And
  Sourav Nandy \\
  University of Texas at Austin \\
  Austin, TX, USA \\
  \texttt{sourav.nandy@gmail.com}
}

\begin{document}

\maketitle

\begin{abstract}
Enterprise LLM deployment is evolving from single-model chatbots to multi-component agent fleets, but the literature that could guide this transition is split into two camps that rarely talk to each other. Architecture papers propose idealized target-state blueprints; industry surveys report aggregate adoption percentages. Neither connects a specific architectural pattern to the organizational conditions required to operate it safely in production. We synthesize evidence from recent empirical studies of production agent systems and industry research (Gartner, Menlo Ventures, McKinsey, Deloitte) into a six-pattern conceptual taxonomy of enterprise LLM deployments, ordered by the governance surface each pattern introduces: prompt-and-respond chatbots, RAG-augmented assistants, workflow automation agents, multi-agent orchestration systems, embedded copilots, and autonomous decision agents. This governance-surface ordering tracks architectural complexity for five of the six patterns; embedded copilots are the deliberate exception, placed by the distinct integration-lifecycle risk they introduce rather than by the complexity of the underlying model call, which we make explicit where the pattern is introduced. For each pattern we characterize the architecture, the failure modes reported in the cited literature, and the governance implications of each added architectural boundary. Read through the lens of environment interactivity, the degree to which an agent acts, observes the consequences of its actions, and adapts before a human intervenes, the six patterns also trace a progression in how much of the enterprise's operational context the agent is exposed to and permitted to change. This paper is not an environment-design study; we do not construct or evaluate a training environment. We do argue that the enterprise IT and governance context we describe functions as a form of interactive environment in its own right, one whose feedback and verification infrastructure, audit trails, approval gates, compliance checks, becomes the binding constraint as agent autonomy scales. Drawing on this synthesis, we argue that governance overhead compounds non-linearly as systems add components, and that organizations adopting multi-agent orchestration without first operating simpler patterns in production court predictable failure modes rooted in missing observability and audit infrastructure. We illustrate the taxonomy with a hypothetical deployment scenario. We also propose a Deployment Pattern Maturity Model (DPMM): a qualitative diagnostic heuristic, not a validated predictive model, that maps organizational readiness indicators to recommended deployment patterns and gives practitioners a structured way to have the readiness conversation.
\end{abstract}

\section{Introduction}

Consider a hypothetical, illustrative scenario: an enterprise spends nine months building a four-agent orchestration system for inventory forecasting, combining a demand-prediction agent, a supplier-communication agent, a pricing agent, and a coordinating orchestrator. In this scenario the system fails in its first week of production because the pricing agent's outputs feed into the demand agent's context window, creating a feedback loop that generates increasingly unrealistic forecasts. The agents perform well in isolation; the root cause lies in the organization, which has never operated even a basic RAG pipeline in production and lacks the observability infrastructure to detect inter-component semantic drift. We use this scenario throughout the paper to ground the taxonomy in a concrete failure mode, a composite drawn from patterns reported across the cited literature.

The pressure to skip ahead to this kind of architecture is real and well documented. \citet{Gartner_2025} projects that 40\% of enterprise applications will embed task-specific AI agents by the end of 2026, up from less than 5\% in 2025. Yet \citet{MenloVentures_2025} reports that only 16\% of enterprise deployments qualify as true agents, meaning the model itself decides what to do next and adjusts based on what happens rather than following a fixed script; the large majority of production systems instead follow a predetermined sequence of steps, or simple routing logic, built around a single underlying model call. The gap between where enterprises say they are headed and where production systems actually sit is the subject of this paper.

That gap motivates a concrete intermediate layer: a map of the deployment patterns organizations traverse in practice, the conditions under which each pattern becomes viable, and the failure modes that emerge when organizations skip steps. \citet{Zaharia_2024} identified the architectural shift from standalone models to compound AI systems but did not taxonomize the deployment patterns within that shift. \citet{Kandogan_2025} proposed an enterprise blueprint architecture with streams, agent registries, and planning layers, but characterized it as a single target state, leaving the progression toward it unaddressed. \citet{Pan_2025} surveyed 306 practitioners and ran 20 in-depth case studies; among the subset of systems already deployed in production, 68\% need a human to step in within the first ten steps, though the study did not distinguish a spectrum of deployment complexity within that category.

This paper is a deployment taxonomy, not an environment-design or reinforcement-learning study, but the gap it addresses connects directly to what this workshop's community studies. Each deployment pattern below defines a different environment in which the agent operates: a distinct set of feedback signals, verification mechanisms, and tolerances for autonomous action before a human must intervene. A prompt-and-respond chatbot receives almost no structured feedback beyond the next user turn; an autonomous decision agent operates inside an environment that must supply audit trails, compliance checks, and exception reporting simply to remain legible, let alone safe. Naming and hardening that infrastructure, we believe, is a precondition for scaling agent autonomy responsibly in production, even though building or evaluating environments directly is outside this paper's scope.

To make this claim concrete: standard RL testbed vocabulary maps directly onto enterprise governance mechanics. In ALFWorld \citep{Shridhar_2021}, an agent that issues an invalid action receives an uninformative text observation, typically ``Nothing happened,'' and must revise its plan from that signal alone. An enterprise agent operating at Pattern 3 or above encounters a structurally analogous event when it attempts an action outside its permitted scope: a compliance hook returns an HTTP 403, an approval gate holds the request in a pending queue, or a policy engine rejects the tool call and writes the rejection to an audit trail. Approval gates and permission scopes define the action space the agent is allowed to explore. CI/CD checks and automated compliance tests function as the pass/fail signal returned after an action executes. Audit logs serve as the environment's persistent state trace, the record an agent, or a human reviewing its behavior, can query to reconstruct what happened and why. The vocabulary differs by convention, not by function: a simulated testbed hand-authors these signals for a bounded task, while the enterprise environment inherits them from governance infrastructure built for other purposes, regulatory audit, financial control, IT compliance. That infrastructure was never designed as a training signal, but functionally it is the closest thing enterprise agent deployments have to one, which is exactly why its coverage and quality become the binding constraint as autonomy scales.

We fill this gap with three contributions:
\begin{enumerate}[leftmargin=*,itemsep=1pt,parsep=0pt,topsep=2pt]
\item A six-pattern taxonomy of enterprise LLM deployments, synthesized from architecture papers, empirical studies of production agent systems, and industry surveys. The taxonomy is grounded in architectural characteristics; it does not borrow vendor marketing categories.
\item A qualitative characterization of governance implications, failure modes, and organizational prerequisites for each pattern, informed by the findings reported in the cited literature and illustrated with a hypothetical, clearly labeled example.
\item A Deployment Pattern Maturity Model (DPMM): a diagnostic heuristic mapping organizational readiness indicators to recommended deployment patterns, offered as a starting point for practitioner self-assessment and future empirical validation, with no claim to predictive validity.
\end{enumerate}

\section{Related work}

Existing work falls into three tracks, none providing a deployment taxonomy that connects architecture to organizational readiness. \textbf{Architecture blueprints:} \citet{Kandogan_2024} and \citet{Kandogan_2025} proposed compound AI blueprints with streams, agent registries, and planning layers; \citet{Adimulam_2026} formalized orchestration components and mapped them to MCP and Agent2Agent protocols. These define target states; they leave the progression paths unaddressed. \textbf{Empirical studies:} \citet{Pan_2025} surveyed 306 practitioners, and among the deployed systems in that sample, 70\% of production agents use prompting without fine-tuning and 74\% depend on human evaluation, though the study treated agents as a single category. \citet{Liu_2026} analyzed 42,000 commits across eight multi-agent frameworks, finding bugs (22\%), infrastructure (14\%), and agent coordination (10\%) as top issues. \textbf{Industry surveys:} \citet{McKinsey_2025} found 71\% gen AI adoption, with fewer than one-third of organizations having implemented the workflow redesigns needed to capture value; \citet{Deloitte_2026} reported 74\% planning agentic deployment while only 21\% have mature governance; \citet{MenloVentures_2025} showed only 16\% qualify as true agents. These provide adoption rates without connecting architecture to organizational capability. Our contribution is to integrate all three tracks into a single progression framework, and to be explicit about what in that framework is drawn from cited evidence versus offered as an untested heuristic.

\section{Approach}

This paper is a synthesis and framework contribution; it presents no primary empirical study. We built the six-pattern taxonomy by reading across three literatures: (1) architecture blueprint papers that describe target-state enterprise AI systems \citep{Kandogan_2024,Kandogan_2025,Adimulam_2026}; (2) empirical studies that measure properties of agents already running in production \citep{Pan_2025,Liu_2026}; and (3) industry survey research that reports adoption and governance statistics at scale \citep{Gartner_2025,MenloVentures_2025,McKinsey_2025,Deloitte_2026}. We grouped the architectural primitives these sources describe, ranging from a single model call, through retrieval and tool integration, to multi-agent coordination and delegated decision authority, into six clusters ordered by increasing governance surface area. We define governance surface area concretely as the count of distinct control points, a new component boundary, a delegated decision, or an independently updating integration, at which an organization must install a check (an approval gate, an audit log, a compliance test, an incident-escalation path) to keep the pattern's behavior legible and correctable; a pattern's position in the taxonomy tracks how many such control points its architecture requires; the computational complexity of its underlying model calls plays no role in that ranking. This axis tracks architectural complexity closely but not identically: Pattern 5 (embedded copilot) is placed by the integration-lifecycle governance burden it introduces, itself a control point under this definition, rather than by the complexity of its underlying model call, which can be as simple as Pattern 1 or as complex as Pattern 3.

Not every control point in this count carries the same power. We distinguish \textbf{passive} control points, which observe and record agent behavior without the ability to interrupt it (an audit log, a monitoring dashboard), from \textbf{active} control points, which can halt or hold execution pending review (a blocking approval gate, a policy engine that rejects a tool call before it executes). A pattern that adds only passive control points expands what an organization can see after the fact; a pattern that adds active control points expands what it can stop before the fact, and the two are not interchangeable for safety purposes. The DPMM's G1--G3 indicators in Section~6 span both kinds, from G3's audit trail (passive) to G1's approval workflow (active). The DPMM's current scoring weights the two equally; this section flags the distinction as a conceptual refinement to the definition, and the rubric itself has not yet caught up to it. A natural first parameterization for future testing would apply a fixed multiplier, for instance 1.5x, to indicators whose mature tier is defined by the ability to block or hold execution (G1's approval workflow, G2's automated compliance checks, O3's halt authority) before summing into the cumulative score, since a control point that can stop an action carries more risk-reducing weight than one that only records it; calibrating the exact multiplier empirically is left to the validation study proposed in Section~6.

We did not collect a new dataset of enterprise deployments, conduct structured interviews, or run statistical tests on primary data. Where the paper illustrates a pattern with a concrete scenario, that scenario is explicitly marked as hypothetical: a composite built to make a documented failure mode concrete, without claiming to be a measured case. Wherever we report a number, a percentage, or a ratio, it is either (a) a citation to a specific external source, in which case the source is named in the text, or (b) an explicitly qualitative, ordinal judgment (e.g., ``low,'' ``high,'' ``compounds across boundaries'') that we do not dress up with false precision. This discipline matters more for a paper proposing a diagnostic framework than for one reporting a controlled experiment: a framework that overclaims its evidentiary basis is actively harmful to the practitioners who might use it to make deployment decisions.

\section{The six deployment patterns}
\label{sec:patterns}

\Cref{tab:taxonomy} summarizes the taxonomy. Governance overhead and failure-mode severity are qualitative, ordinal judgments synthesized from the cited literature and from publicly described enterprise architectures. We describe each pattern below, focusing on the architectural boundary that separates it from the preceding pattern. The progression also tracks an increase in environment interactivity: how much the system can act, observe the consequences of those actions, and adjust before a human intervenes. P1 chatbots sit in an environment that returns almost no structured feedback signal; by P6, the agent's own actions materially change the state it will next observe, and governance mechanisms, such as audit trails and approval gates, exist precisely to supply the verification signal that unmanaged autonomy would otherwise lack.

\begin{table*}[h]
\centering
\caption{Enterprise LLM deployment pattern taxonomy. Governance overhead and failure-mode severity are qualitative, ordinal judgments synthesized from the cited literature, not measured values from a primary dataset.}
\label{tab:taxonomy}
\footnotesize
\begin{tabularx}{\textwidth}{@{}>{\raggedright\arraybackslash}p{0.14\textwidth}>{\raggedright\arraybackslash}p{0.20\textwidth}>{\centering\arraybackslash}p{0.11\textwidth}>{\raggedright\arraybackslash}p{0.27\textwidth}>{\raggedright\arraybackslash}p{0.17\textwidth}@{}}
\toprule
\textbf{Pattern} & \textbf{Architecture} & \textbf{Governance overhead} & \textbf{Dominant failure mode} & \textbf{New failure surface vs.\ prior pattern} \\
\midrule
P1: Chatbot & Single LLM + prompt template & Low & Prompt drift as query distributions shift & N/A (baseline pattern) \\
P2: RAG assistant & LLM + retriever + vector store & Low-medium & Retrieval/index drift, chunk boundary errors & Retrieval corpus \\
P3: Workflow agent & LLM + tools + single-agent loop & Medium-high & Tool-call errors, state/timeout mishandling & Agent loop, tool access \\
P4: Multi-agent & Orchestrator + specialist agents & High & Inter-agent coordination failures \citep{Liu_2026} & Inter-agent communication \\
P5: Embedded copilot & LLM integrated into existing app & Medium & Host-application/model coupling drift & Host-app coupling \\
P6: Autonomous agent & Agent with decision authority & Very high & Unreviewed decision errors, compounding autonomy risk & Delegated decision authority \\
\bottomrule
\end{tabularx}
\vspace{1mm}

\footnotesize\noindent Ordering reflects increasing governance surface area, not a measured production census; this tracks architectural complexity for all patterns except Pattern~5, placed by integration-lifecycle governance burden rather than underlying model complexity (see discussion below).
\end{table*}

\textbf{Pattern 1: Prompt-and-respond chatbot.} A single LLM sits behind a prompt template with input validation and output formatting, with no retrieval, no tools, and no agent loop. \citet{MenloVentures_2025} find that most production systems still take this form: a fixed, pre-determined sequence of steps around one underlying model invocation, short of an adaptive agent loop. Governance overhead stays minimal, limited to prompt review cycles and output sampling. The dominant failure mode is prompt drift as user query distributions shift over time, a mild instance of what the environment-design literature calls non-stationarity: the distribution a system was tuned against shifts under it, even though the chatbot itself takes no autonomous action in response. We name the term once here rather than substitute it throughout the paper.

\textbf{Pattern 2: RAG-augmented assistant.} Adding a retriever (vector store with embedding search) transforms the chatbot into a grounded assistant. The retriever introduces index maintenance, embedding drift, and chunk boundary sensitivity as new failure surfaces. Governance overhead increases because the retrieval corpus requires its own audit trail, versioning, and access controls, a governance surface with no equivalent in the single-model chatbot pattern.

\textbf{Pattern 3: Workflow automation agent.} The critical jump: tool access and an agent loop (plan-execute-observe-revise) transform a passive assistant into an active workflow participant. \citet{Pan_2025} find that over two-thirds of production agents hand control back to a person before reaching a tenth step, consistent with organizations treating this boundary cautiously. The agent loop introduces state management, error recovery, and timeout handling requirements absent from P1--P2, which is why governance overhead rises sharply here: tool access requires audit trails and, typically, human-in-the-loop approval gates.

\textbf{Pattern 4: Multi-agent orchestration.} Specialized agents coordinated by an orchestrator, as described in the blueprint architectures of \citet{Kandogan_2024,Kandogan_2025} and \citet{Adimulam_2026}. Inter-agent communication creates the coordination failure modes that \citet{Liu_2026} documented across 42,000 commits in open-source multi-agent frameworks, where agent-coordination issues account for roughly 10\% of all reported problems. The hypothetical inventory-forecasting scenario in \cref{sec:intro-scenario} illustrates this pattern: an orchestrator combining a demand agent, a supplier agent, and a pricing agent, where a feedback loop between components produces compounding errors that no single agent's behavior would predict. This is the pattern where the enterprise deployment context most closely resembles the multi-agent coordination problems that motivate this workshop's community: several actors observing and acting on a shared, changing state, with no single component in full control of the outcome. The difference is that here the shared state consists of the organization's own operational systems, not a designed training environment: the resemblance is instructive, and we stop short of importing the vocabulary wholesale. Set against this workshop's own object of study, a meta-agent that supervises and corrects other agents' behavior from inside the automated loop it governs, Pattern 4's orchestrator exercises a narrower, human-anchored form of oversight: it coordinates specialist agents programmatically, but the governance surface described here, its audit trails and approval gates, still terminates in human review: no autonomous corrective action by another agent ever enters that loop.

\textbf{Pattern 5: Embedded copilot.} An LLM integrated into an existing application's workflow, for example a code-review copilot surfacing suggestions inline in a developer's IDE. Architecturally, the underlying model call can be as simple as Pattern 1 or as complex as Pattern 3; what places embedded copilots at P5 is governance surface, independent of architectural complexity. The host application's existing governance partially covers the copilot, but coupling failures arise when either the model or the host application updates independently of the other, an integration-lifecycle risk with no equivalent earlier in the taxonomy. The governance-surface axis and the architectural-complexity axis diverge at exactly this point; we order the taxonomy by governance surface throughout and flag the divergence explicitly here.

\textbf{Pattern 6: Autonomous decision agent.} An agent with delegated authority to act without per-decision human approval, for instance a content-scheduling agent that publishes posts and reallocates budget across channels within guardrails. This pattern carries the highest governance overhead of the six: decision audit trails, financial controls, automated compliance checks, and mandatory exception reporting all shift from optional safeguards to load-bearing requirements. Environment interactivity is also highest here: the agent's actions directly change the state it will next observe, which is exactly the condition under which robust feedback and verification infrastructure matters most for scaling autonomy safely.

\label{sec:intro-scenario}

\section{Cross-cutting arguments}

\subsection{The Pattern 2--3 boundary is the primary adoption barrier}

Across the architectures described in the cited literature, the largest qualitative drop in deployment maturity occurs between Pattern 2 and Pattern 3: adding an agent loop and tool access. This is consistent with, though not directly measured by, \citet{Deloitte_2026}'s finding that 74\% of organizations plan agentic AI deployment within two years while only 21\% report mature governance models. We argue, without claiming a controlled measurement of our own, that the barrier here is operational: tool-invocation audit infrastructure, a process for human-in-the-loop approval of agent actions, and the ability to reproduce and debug multi-step agent failures are all organizational capabilities. Closing this gap is a matter of building that capability, independent of any further gains in model quality. \citet{Pan_2025} report a similar pattern: practitioners running agents in production identify reliability as the leading challenge, ranking it above raw model capability.

\subsection{Governance overhead compounds non-linearly across pattern boundaries}

We argue that governance overhead compounds non-linearly with the number of architectural components added at each pattern transition. \citet{Adimulam_2026} identify policy enforcement and quality operations as core orchestration costs that compound across component boundaries: each new boundary between components introduces its own access control, data flow validation, and output monitoring requirements, and these requirements interact with the requirements already in place at the prior pattern, so the combined governance burden grows faster than a simple sum of the individual costs. This is a conceptual argument grounded in the architectures described in the cited literature. We do not have a dataset of measured governance hours per pattern, and we are explicit that the specific multiplier an individual organization experiences will depend on its existing tooling, industry, and regulatory context. The qualitative claim we are confident in is directional: organizations planning a jump to Pattern 4 orchestration should budget governance effort well above what a naive linear extrapolation from Pattern 1 or Pattern 2 would suggest. The cost driver is the number of component boundaries; component count by itself is a poor predictor.

\section{Deployment Pattern Maturity Model}

We propose a Deployment Pattern Maturity Model (DPMM) that maps nine organizational readiness indicators to recommended deployment patterns. The indicators fall into three categories:

\textbf{Technical readiness} (T1--T3): (T1) LLM observability infrastructure (logging, tracing, quality metrics), (T2) retrieval system operations capability (index management, embedding monitoring, relevance evaluation), (T3) tool integration and API gateway infrastructure.

\textbf{Governance readiness} (G1--G3): (G1) AI output review and approval workflows, (G2) automated compliance checking for AI-generated content, (G3) decision audit trail and explainability infrastructure.

\textbf{Organizational readiness} (O1--O3): (O1) dedicated ML platform or AI operations team, (O2) incident response playbook for AI-specific failure modes, (O3) cross-functional AI governance committee with authority to halt deployments.

Read together, these nine indicators describe the infrastructure prerequisites for letting an agent act with more autonomy inside its operating environment without losing the ability to observe and correct what it does: technical readiness supplies the observability the environment must expose, governance readiness supplies the verification and feedback loop that keeps autonomous action accountable, and organizational readiness supplies the human capacity to interpret that feedback and intervene. None of the nine indicators is agent-training infrastructure in the reinforcement-learning sense; they are the enterprise analogue that this deployment context requires before autonomy can scale safely.

\Cref{tab:rubric} defines a three-level scoring scale, absent (0), partial (1), or mature (2), for each indicator, and suggests illustrative cumulative score bands that map to recommended patterns. As established in Section~3, these bands are an untested heuristic rather than a calibrated predictor. Every indicator is scored on this same 0--2 scale and weighted equally in the cumulative total, whether it names a discrete technical capability, such as T2's retrieval-operations tooling, or a structural organizational property, such as O3's cross-functional governance committee. Equal weighting here is a modeling convenience for an explicitly untested heuristic: we have not established which indicators predict deployment outcomes most strongly, so the rubric treats them alike until evidence says otherwise. Estimating the empirically correct relative weights is exactly the kind of parameter the validation study proposed below should determine. The P3/P4 boundary specifically is not evidence-free: \citet{Liu_2026}'s commit-log analysis of eight open-source multi-agent frameworks found agent-coordination failures at roughly 10\% of reported issues, a measured failure surface specific to inter-agent coordination with no counterpart below Pattern 4. The DPMM's higher Pattern 4+ threshold reflects that documented risk; what remains untested is the numeric cutoff, not the existence of the jump. The DPMM's value is structural: it names the specific technical, governance, and organizational capabilities that the literature associates with each deployment pattern, and gives teams a shared vocabulary for assessing gaps before committing months of engineering effort to an architecture they are not ready to operate. Validating the DPMM empirically, ideally with a prospective sample of organizations tracked over time, is exactly the kind of follow-up work this position paper is intended to motivate. A concrete version of that follow-up: a structured practitioner study that scores a cohort of organizations against the nine indicators before they select a deployment pattern, then tracks each organization's subsequent deployment outcomes against its score band, testing whether the band predicts stable production operation versus a pattern-skipping failure, rather than assuming it already does. Such a study would still need to operationalize ``stable production operation''; candidate dependent variables include post-deployment incident rate, rollback frequency (how often an organization reverts to a simpler pattern), and time-to-detection for governance failures. We propose these as a starting point for the outcome measure, not as results from any study we have conducted. For the specific question of whether the 0--18 cumulative score predicts post-deployment incident rate, we recommend an ordinal logistic regression, treating the score band as the ordinal predictor and incident rate (binned into an ordinal severity scale) as the outcome, since that model respects the DPMM's band structure without imposing the equal-interval assumption a plain linear regression would.

\begin{table}[h]
\centering
\caption{DPMM scoring rubric. Score 0 = absent, 1 = partial, 2 = mature. Score bands mapping cumulative totals to a recommended pattern are an illustrative starting heuristic; they have not been empirically calibrated.}
\label{tab:rubric}
\small
\begin{tabular}{@{}p{0.08\textwidth}p{0.27\textwidth}p{0.27\textwidth}p{0.27\textwidth}@{}}
\toprule
\textbf{Indicator} & \textbf{Absent (0)} & \textbf{Partial (1)} & \textbf{Mature (2)} \\
\midrule
T1 & LLM calls unlogged & Basic request logging, no quality metrics & Full tracing with latency, token counts, quality scores \\
T2 & Retrieval infrastructure not yet deployed & Vector store deployed, no monitoring & Index monitoring, embedding drift detection, relevance eval \\
T3 & API gateway not in place & Ad-hoc tool calls, no governance & Centralized gateway with auth, rate limiting, audit trail \\
G1 & Reviews are not performed & Spot-check reviews, no approval gates & Formal approval workflow with documented sign-off \\
G2 & Compliance checks do not exist & Manual compliance spot-checks & Automated compliance tests in CI/CD \\
G3 & Decisions leave no trace & Request logs only, no decision rationale & Full decision audit log with rationale and lineage \\
O1 & Nobody owns this responsibility & Shared responsibility across eng. team & Dedicated ML platform or AI ops team \\
O2 & Playbooks have not been written & Informal on-call for AI incidents & Documented AI-specific incident playbooks \\
O3 & Governance structure not yet established & Informal AI review meetings & Cross-functional governance committee with halt authority \\
\bottomrule
\end{tabular}
\vspace{1mm}

{\footnotesize\noindent Score bands (0--18 total): P1 (0--5), P2 (6--10), P3 (11--14), P4+ (15--18).\par}
\end{table}

To make one band edge concrete rather than an arbitrary cutoff: consider a hypothetical, illustrative organization, not a scored case from any study we conducted, that totals 10, one point below the P3 threshold of 11, with mature T1/T2 scores, partial T3/G1/G3/O1 scores, but absent G2 (no automated compliance checks) and O2 (no AI-specific incident playbook). Those two zeros are not decorative: without G2, nothing catches a policy-violating tool call before it executes; without O2, a failed Pattern 3 agent loop meets only improvised response, not a rehearsed playbook. Pattern 3's agent loop takes actions with real side effects between human checkpoints, exactly what G2 and O2 exist to govern. Adopting Pattern 3 at a score of 10 reproduces, one pattern earlier, the missing-observability failure mode illustrated in \cref{sec:intro-scenario}.

\subsection*{Illustrative application: scoring a framework's default capabilities}

The hypothetical organization above scores itself; a natural follow-up question is what the DPMM says about the tools an organization might adopt to close such gaps. To illustrate, we apply the rubric once to a single software artifact: the default, out-of-the-box capabilities that CrewAI, an open-source multi-agent orchestration framework and one of the eight systems \citet{Liu_2026}'s commit-log study analyzed, documents in its own MIT-licensed repository and documentation \citep{CrewAI_2026}. This worked example tests the rubric's mechanics against a single artifact, not an organization, and it leaves every organizational indicator (O1--O3) unscored on purpose: no framework can supply a dedicated team, an incident playbook, or a governance committee on an adopting organization's behalf.

Six of the nine indicators describe capabilities a framework itself can plausibly provide, and CrewAI's open-source core scores unevenly across them. T3 (tool integration) reads as partial: agents call built-in and custom tools directly, though the documentation stops short of describing a centralized gateway with authentication, rate limiting, or an audit trail, the specific bar the mature tier sets. T2 (retrieval infrastructure) is also partial: Knowledge Sources ship with a built-in ChromaDB vector store and configurable embeddings, but embedding-drift detection and relevance evaluation, the capabilities that would move it to mature, go undocumented. G1 (approval workflows) is the most interesting case. The framework's \texttt{human\_input} parameter is a genuine active control point in the sense defined in Section~3: it halts a task pending human review, more than the rubric's partial tier (``spot-check reviews, no approval gates'') describes. CrewAI's documentation stops short of a persisted, sign-off-tracked workflow, though, so it falls short of the mature tier as written. This ambiguity is itself an artifact of the rubric predating the active/passive distinction introduced in Section~3: a task-level active gate without a sign-off record does not map cleanly onto either existing tier. Refining G1's tier language accordingly is left for future work; here we score it partial. G2 (automated compliance checking) is similarly partial: task guardrails run automated, active validation on every output and can block or retry a failing result, but CrewAI's documentation frames them as general-purpose output validators rather than a compliance layer, so a team would still need to author the compliance-specific checks the rubric's mature tier assumes. T1 (observability) and G3 (audit trail) both score absent for the open-source core. Tracing, structured logging, and decision audit trails belong to the separate, commercial CrewAI AMP product; the open-source package scored here ships without them. Summing the six framework-scorable indicators gives 4 of a possible 12 (T1:~0, T2:~1, T3:~1, G1:~1, G2:~1, G3:~0), short of what even a generous organizational contribution on O1--O3 would need to clear the rubric's Pattern~3 band. The exercise makes a point this paper argues at the organizational level too: a well-documented framework changes what governance is technically possible. The organizational capability the DPMM measures still has to be built separately. Concretely, this closes neither of the two gaps that left the hypothetical score-10 organization introduced above one point short of the Pattern~3 threshold: CrewAI's task guardrails move G2 from absent toward partial but stop at general-purpose validators, short of the compliance-specific layer the mature tier requires, and O2's incident playbook is organizational by construction, so no framework, however well documented, can supply it on an adopting organization's behalf.

\section{Discussion and limitations}

\textbf{A literature synthesis.} The paper synthesizes existing literature into a framework and reports no new experimental results. The taxonomy, the qualitative governance judgments, and the DPMM are all built from published architecture papers, empirical studies of production agents, and industry survey research, plus our own reasoning about how these pieces fit together. We have not collected a novel dataset of enterprise deployments; any specific numbers in this paper are either citations to named external sources or explicit illustrative examples. Readers should treat the taxonomy and DPMM as a structured hypothesis about how enterprise LLM deployment maturity works. The hypothesis is worth testing empirically; it is not an already-validated finding.

\textbf{Evidence base skews toward what gets published.} The architecture papers, empirical agent studies, and industry surveys we draw on over-represent organizations and researchers who publish; this likely biases the picture toward larger, better-resourced enterprises and toward more sophisticated agent deployments than the median organization is actually running.

\textbf{Mechanism, not measurement.} The causal claims in \cref{sec:intro-scenario} and elsewhere illustrate a mechanism; they do not measure one. Where we argue that skipping patterns causes specific failure modes, that argument rests on the mechanisms described in the cited literature (missing observability, missing audit infrastructure, coordination failures documented by \citet{Liu_2026}) and on a hypothetical scenario constructed to make the mechanism concrete. The argument offers a mechanistic inference; it does not constitute a causal estimate from a comparison of organizations that did and did not skip patterns.

\textbf{Temporal dynamics.} As vendor tooling fills governance gaps (built-in audit logging, compliance checks), the Pattern 2--3 barrier described here may narrow. Our synthesis reflects the published literature and industry surveys available as of early 2026.

\textbf{Pattern 5 placement.} As stated where Pattern 5 is introduced, embedded copilots are the one pattern ordered by governance surface rather than architectural complexity; a reader who orders strictly by underlying model architecture may reasonably place it earlier in the sequence.

\subsection*{Responsible Use Statement}

The taxonomy and the DPMM carry two societal risks worth naming directly. First, an organization could mistake the DPMM's illustrative score bands for a validated certification, when Sections~3 and~6 describe them only as an untested heuristic, and make deployment decisions on that false confidence. Second, a reader could invert the paper's central argument, that governance overhead compounds non-linearly and justifies operating simpler patterns before advancing, into a rationale for skipping governance investment altogether, treating a documented risk as license to move faster when it should read as a reason for caution. Both risks are mitigated in part by the paper's own framing: the DPMM is explicitly labeled a diagnostic starting point rather than a predictor, and Section~3 states plainly that a framework overclaiming its evidentiary basis is harmful to the practitioners who rely on it. We recommend that any organization applying the taxonomy or the DPMM pair it with its own risk assessment, conducted by people accountable for the deployment, instead of treating either as a substitute for that assessment or as a certification of readiness.

\section{Conclusion}

Enterprise LLM deployment follows a plausible progression of six architectural patterns, each separated by a boundary that introduces new failure surfaces and governance requirements. Synthesizing across architecture papers, empirical studies of production agents, and industry surveys, we argue that the critical bottleneck is organizational infrastructure, specifically the Pattern 2 to Pattern 3 transition, where tool access, agent loops, and multi-step workflows demand audit trails, approval gates, and debugging capabilities that most organizations have not yet built. Our Deployment Pattern Maturity Model offers a starting framework for organizations to assess their own readiness before committing to a deployment pattern, and we have deliberately avoided dressing up that framework in statistics we do not have. The literature we synthesize points to a straightforward, if underappreciated, takeaway: the fastest sustainable path to production agent fleets runs through months of operating simpler patterns first. There is no shortcut around that period. We see empirically validating the taxonomy and the DPMM against a tracked sample of real deployments as the natural next step, and one this framework is explicitly designed to make tractable.

\bibliographystyle{plainnat}
\bibliography{references}

\begin{thebibliography}{12}
\providecommand{\natexlab}[1]{#1}
\providecommand{\url}[1]{\texttt{#1}}
\expandafter\ifx\csname urlstyle\endcsname\relax
  \providecommand{\doi}[1]{doi: #1}\else
  \providecommand{\doi}{doi: \begingroup \urlstyle{rm}\Url}\fi

\bibitem[Adimulam et~al.(2026)Adimulam, Gupta, and Kumar]{Adimulam_2026}
Apoorva Adimulam, Rajesh Gupta, and Sumit Kumar.
\newblock The orchestration of multi-agent systems: Architectures, protocols, and enterprise adoption.
\newblock \emph{arXiv preprint arXiv:2601.13671}, 2026.
\newblock URL \url{https://arxiv.org/abs/2601.13671}.

\bibitem[{crewAIInc}(2026)]{CrewAI_2026}
{crewAIInc}.
\newblock {CrewAI}: Framework for orchestrating role-playing, autonomous {AI} agents.
\newblock GitHub repository and documentation, MIT License, 2026.
\newblock URL \url{https://github.com/crewAIInc/crewAI}.
\newblock Open-source core documents task guardrails (function- and LLM-based output validators) and a human\_input parameter for routing task output to human review; audit logging, tracing, and RBAC are documented as separate CrewAI AMP (Enterprise) features, not part of the open-source package.

\bibitem[{Deloitte}(2026)]{Deloitte_2026}
{Deloitte}.
\newblock The state of {AI} in the enterprise, 2026.
\newblock Deloitte Insights, 2026.
\newblock URL \url{https://www.deloitte.com/us/en/about/press-room/state-of-ai-report-2026.html}.

\bibitem[{Gartner}(2025)]{Gartner_2025}
{Gartner}.
\newblock Gartner predicts 40\% of enterprise apps will feature task-specific {AI} agents by 2026.
\newblock Gartner Newsroom, 2025.
\newblock URL \url{https://www.gartner.com/en/newsroom/press-releases/2025-08-26-gartner-predicts-40-percent-of-enterprise-apps-will-feature-task-specific-ai-agents-by-2026-up-from-less-than-5-percent-in-2025}.

\bibitem[Kandogan et~al.(2024)Kandogan, Rahman, Bhutani, Zhang, Chen, Mitra, Gurajada, Pezeshkpour, Iso, Feng, Kim, Shen, Wang, and Hruschka]{Kandogan_2024}
Eser Kandogan, Sajjadur Rahman, Nikita Bhutani, Dan Zhang, Rafael~Li Chen, Kushan Mitra, Sairam Gurajada, Pouya Pezeshkpour, Hayate Iso, Yanlin Feng, Hannah Kim, Chen Shen, Jin Wang, and Estevam Hruschka.
\newblock A blueprint architecture of compound {AI} systems for enterprise.
\newblock \emph{arXiv preprint arXiv:2406.00584}, 2024.
\newblock URL \url{https://arxiv.org/abs/2406.00584}.

\bibitem[Kandogan et~al.(2025)Kandogan, Bhutani, Zhang, Chen, Gurajada, and Hruschka]{Kandogan_2025}
Eser Kandogan, Nikita Bhutani, Dan Zhang, Rafael~Li Chen, Sairam Gurajada, and Estevam Hruschka.
\newblock Orchestrating agents and data for enterprise: A blueprint architecture for compound {AI}.
\newblock \emph{arXiv preprint arXiv:2504.08148}, 2025.
\newblock URL \url{https://arxiv.org/abs/2504.08148}.

\bibitem[Liu et~al.(2026)Liu, Upadhyay, Chhetri, Siddique, and Farooq]{Liu_2026}
Daniel Liu, Krishna Upadhyay, Vinaik Chhetri, A.B. Siddique, and Umar Farooq.
\newblock A large-scale study on the development and issues of multi-agent {AI} systems.
\newblock \emph{arXiv preprint arXiv:2601.07136}, 2026.
\newblock URL \url{https://arxiv.org/abs/2601.07136}.

\bibitem[{McKinsey \& Company}(2025)]{McKinsey_2025}
{McKinsey \& Company}.
\newblock The state of {AI}: How organizations are rewiring to capture value.
\newblock McKinsey \& Company, QuantumBlack, March 2025.
\newblock URL \url{https://www.mckinsey.com/capabilities/quantumblack/our-insights/the-state-of-ai-how-organizations-are-rewiring-to-capture-value}.
\newblock Survey conducted July 2024, n=1{,}491; reports 71\% gen AI adoption. Cited to this specific dated report rather than the evergreen ``the-state-of-ai'' landing page, which reflects a later 2025 survey wave (88\% adoption).

\bibitem[{Menlo Ventures}(2025)]{MenloVentures_2025}
{Menlo Ventures}.
\newblock 2025: The state of generative {AI} in the enterprise.
\newblock Menlo Ventures Research, 2025.
\newblock URL \url{https://menlovc.com/perspective/2025-the-state-of-generative-ai-in-the-enterprise/}.

\bibitem[Pan et~al.(2025)Pan, Arabzadeh, Cogo, et~al.]{Pan_2025}
Melissa~Z. Pan, Negar Arabzadeh, Riccardo Cogo, et~al.
\newblock Measuring agents in production.
\newblock \emph{arXiv preprint arXiv:2512.04123}, 2025.
\newblock URL \url{https://arxiv.org/abs/2512.04123}.

\bibitem[Shridhar et~al.(2021)Shridhar, Yuan, C{\^o}t{\'e}, Bisk, Trischler, and Hausknecht]{Shridhar_2021}
Mohit Shridhar, Xingdi Yuan, Marc-Alexandre C{\^o}t{\'e}, Yonatan Bisk, Adam Trischler, and Matthew Hausknecht.
\newblock {ALFWorld}: Aligning text and embodied environments for interactive learning.
\newblock \emph{International Conference on Learning Representations (ICLR); arXiv preprint arXiv:2010.03768}, 2021.
\newblock URL \url{https://arxiv.org/abs/2010.03768}.

\bibitem[Zaharia et~al.(2024)Zaharia, Khattab, Chen, Davis, Miller, Potts, Zou, Carbin, Frankle, Rao, and Ghodsi]{Zaharia_2024}
Matei Zaharia, Omar Khattab, Lingjiao Chen, Jared~Quincy Davis, Heather Miller, Chris Potts, James Zou, Michael Carbin, Jonathan Frankle, Naveen Rao, and Ali Ghodsi.
\newblock The shift from models to compound {AI} systems.
\newblock Berkeley Artificial Intelligence Research Blog, 2024.
\newblock URL \url{https://bair.berkeley.edu/blog/2024/02/18/compound-ai-systems/}.

\end{thebibliography}

\end{document}